\documentclass[preprint,12pt]{elsarticle}

\usepackage{amsmath,amssymb}
\usepackage{graphicx}
\usepackage{booktabs}
\usepackage{multirow}
\usepackage{xcolor}
\usepackage{array}
\usepackage{pdflscape}
\usepackage{float}
\usepackage[export]{adjustbox}
\usepackage[hidelinks]{hyperref}

\biboptions{numbers,sort&compress}
\newcommand{\pp}{\,pp}

\journal{Renewable Energy}

\begin{document}

\begin{frontmatter}

\title{Do Longer Site Histories and Neighbour Data Add Up? Overlapping Information In Short-term Photovoltaic Forecasting and Sample-conditioned Input Gating}

\author[aff1]{Sun Ze}
\author[aff1,aff2]{Zhou Liguo\corref{cor1}}
\ead{zhouliguo@chnu.edu.cn}
\author[aff1]{Xu Yuqing}
\author[aff1]{Yu Lei}
\author[aff1]{Jiang Mingming}
\author[aff2]{Alois Knoll}

\cortext[cor1]{Corresponding author.}
\affiliation[aff1]{organization={School of Computer Science and Technology, Huaibei Normal University},
            city={Huaibei},
            country={China}}
\affiliation[aff2]{organization={Chair of Robotics, Artificial Intelligence and Real-time Systems, Technical University of Munich},
            city={Munich},
            country={Germany}}

\begin{abstract}
Short-term photovoltaic (PV) forecasters are routinely supplied with both longer site histories and additional neighbouring systems on the implicit assumption that their benefits combine additively. We test this assumption with a controlled $2\times2\times2$ factorial design spanning history length, neighbour count and weather input count across six model families on two public benchmarks: GEFCom2014-Solar with de-accumulated ECMWF forecasts (365 test days) and 25 rooftop systems from the Ausgrid Solar Home archive (273 test days). On the two audited benchmarks, the time--space interaction is positive in the reported evaluation blocks, indicating that a longer history reduces forecast error less once neighbouring sites are available: across all six model families on GEFCom2014 with forecast origins spanning the day (0.10--0.69 percentage points (pp) of daytime nMAE, Holm-adjusted $p<0.01$), and across four of six families on Ausgrid-25. In a learning-curve experiment, this overlap does not diminish with larger training sets for three of the four families tested, consistent with shared information rather than finite-sample estimation noise on the one-year training range evaluated here; channel-independent PatchTST is the main exception. We also evaluate a lightweight front end that reweights history blocks, neighbours and weather inputs per sample. While it improves each of four neural backbones over its validation-selected static input set (0.11--0.65\pp\ on GEFCom2014; 0.16--0.45\pp\ relative to full inputs on Ausgrid-25), a statically configured LightGBM remains the most accurate model on GEFCom2014, and a parameter-matched gate driven by raw observations performs as well as one driven by engineered physical indicators. Practically, the value of any candidate telemetry stream should be assessed jointly with the streams already in operation.
\end{abstract}

\begin{highlights}
\item Factorial audit of history, neighbour and weather inputs over six model families
\item Longer site history and neighbour data overlap rather than add up in most families
\item Overlap persists as training data grow, consistent with shared information
\item Sample-conditioned gating improves neural backbones but not beyond tuned LightGBM
\item Physical indicators add no consistent value over raw observations for gating
\end{highlights}


\end{frontmatter}

\section{Introduction}
\label{sec:intro}

Short-term forecasts of photovoltaic (PV) generation underpin reserve scheduling, distribution congestion management and electricity market bidding \citep{antonanzas2016review}. Data-driven forecasters rely primarily on three information sources: historical telemetry from the target plant, synchronous measurements from neighbouring installations, and numerical weather prediction (NWP) or reanalysis fields. Each source provides clear value in isolation: neighbouring plants sharpen near-term advection estimates \citep{agoua2021multisource}, graph neural architectures capture regional spatio-temporal dependencies \citep{simeunovic2022gnn,simeunovic2022tsmgat}, and cross-modal networks fuse historical power with forward-looking weather trajectories \citep{crossunet2026}.

In operational practice, however, an operator whose system already ingests a long generation archive and weather forecasts must decide whether integrating neighbouring telemetry justifies the additional infrastructure, and vice versa. That decision hinges on whether the accuracy gains from distinct input axes add up. If an extended target history and synchronous neighbour series encode overlapping information about the prevailing cloud regime, adding the second stream yields diminishing returns once the first is present. Prior studies that perturb one input axis at a time \citep{zeng2023dlinear,shi2024scaling,ahuja2026retrieval} or screen a single static subset \citep{multisite_selection_se,pan2022gamma} cannot resolve this question, because it concerns cross-axis statistical interactions rather than main effects.

This study makes three contributions:
\begin{enumerate}
\item \textbf{Factorial measurement of cross-axis input interactions.} We estimate all second- and third-order interaction contrasts across history length ($T$), neighbour count ($S$) and weather input count ($V$) using a complete $2\times2\times2$ factorial design for six model families on two public benchmarks, paired with day-block bootstrap intervals and Holm multiplicity control. The time--space interaction is the most robust pattern: positive across all six families on GEFCom2014 with full-day origins and across four of six families on Ausgrid-25 (Section~\ref{sec:res-interaction}).
\item \textbf{Diagnostic evidence on its origin.} A learning-curve analysis, regime-stratified estimates and controlled structural interventions show that, for most families, the overlap is consistent with shared physical information between history and neighbours rather than finite-sample estimation noise (Sections~\ref{sec:res-interaction} and \ref{sec:mechanism}).
\item \textbf{Empirical evaluation of sample-conditioned input gating.} We benchmark a lightweight front end that reweights all three input axes per sample against static input selection, an unconditioned variable-selection network, a tuned gradient-boosting baseline and a parameter-matched gate driven solely by raw observations (Section~\ref{sec:res-plugin}).
\end{enumerate}

We disclose clearly where gating fails to add value: a statically configured LightGBM remains the most accurate model on GEFCom2014; engineered physical indicators do not outperform raw observations as gating inputs; and hard pruning reduces the count of scalar values read per forecast without lowering inference latency.

\section{Related work}
\label{sec:related}

\paragraph{Input scale in time-series forecasting}
Empirical scaling analyses show that larger training sets reliably improve forecasting accuracy, whereas larger parameter counts and longer look-back windows need not \citep{shi2024scaling}. Linear projections can match transformer forecasters partly because self-attention struggles to exploit extended look-back contexts \citep{zeng2023dlinear}, and forecast error can increase monotonically with context length in continuous-context models \citep{ahuja2026retrieval}. These investigations focus solely on the temporal axis of individual series.

\paragraph{Multi-source PV forecasting and input selection}
Spatio-temporal PV forecasting using neighbouring installations is well established \citep{agoua2021multisource,simeunovic2022gnn,simeunovic2022tsmgat}. Recent deep architectures combine historical generation with NWP fields \citep{crossunet2026} or pair physics-aware retrieval with frozen foundation models \citep{fan2026parapv}. To curb input redundancy, Chen et al.~\cite{multisite_selection_se} develop interpretable multi-site screening and fusion, while Pan et al.~\cite{pan2022gamma} combine the Gamma test with multi-objective search to optimise separate input subsets for discrete micro-weather classes; regime-switching models have a long tradition in solar forecasting \citep{mccandless2016regime}. A recent empirical audit further demonstrates that input feature selection can alter accuracy more strongly than choosing among competitive learning algorithms \citep{xaipv2026}.

\paragraph{Variable selection and missing inputs}
The variable-selection network (VSN) of the Temporal Fusion Transformer computes input weights from a static context \citep{lim2021tft}; penalising active gate mass parallels $L_0$-regularised sparsity \citep{louizos2018l0}; and structured modality dropout trains networks to tolerate absent streams \citep{neverova2016moddrop}. In PV forecasting, resilience to degraded NWP availability and cold-start transfer to unseen plants have been achieved via masked multi-site pretraining \citep{foundationpv2026}, clear-sky residual modelling \citep{phystrans2026} and covariate collaboration under severe missingness \citep{yan2026missing}. We claim no methodological novelty for missingness handling.

\paragraph{Positioning}
To our knowledge, no prior PV forecasting study quantifies cross-axis interaction effects among temporal history, spatial neighbours and weather inputs via a controlled multi-family factorial design. Our primary contribution lies in this measurement and its mechanistic interpretation; the gating front end is evaluated as one practical response.

\section{Problem formulation}
\label{sec:problem}

\subsection{Forecasting task}
Let $P_{i,t}\in[0,1]$ denote the capacity-normalised generation of site $i$ at hourly interval $t$. From information available at forecast origin $t$, a forecaster outputs $\hat{P}_{i,t+h}$ across horizons $h=1,\dots,H$ ($H=6$), drawing on three controllable input axes: $T$, the look-back length of the target plant's history; $S$, the number of synchronous neighbouring sites whose recent histories are supplied; and $V$, the number of meteorological channels.

\subsection{Interaction contrasts}
For a given model family, define risk $R(T,S,V)$ as the expected daytime absolute error. With two levels per axis ($T_1<T_2$, $S_1<S_2$, $V_1<V_2$), the conditional time--space interaction at weather level $V$ is
\begin{equation}
I_{TS}(V)=R(T_2,S_2,V)-R(T_2,S_1,V)-R(T_1,S_2,V)+R(T_1,S_1,V),
\label{eq:its}
\end{equation}
and we report its symmetric average across both weather levels, $I_{TS}=\tfrac12[I_{TS}(V_1)+I_{TS}(V_2)]$. The contrasts $I_{TV}$ and $I_{SV}$ are defined analogously, and the third-order contrast is $I_{TSV}=I_{TS}(V_2)-I_{TS}(V_1)$. Because $R$ measures error, $I_{TS}>0$ signifies that extending history reduces error less (or increases error more) when neighbours are present than when they are absent: the two streams \emph{overlap}. Conversely, $I_{TS}<0$ indicates \emph{complementarity}.

\subsection{Two sources of a positive interaction}
\label{sec:two-sources}
For the Bayes-optimal predictor, enlarging the information set cannot raise risk: if $\mathcal{F}_1\subseteq\mathcal{F}_2$, then $R^\ast(\mathcal{F}_2)\le R^\ast(\mathcal{F}_1)$. Although this monotonicity rules out an \emph{absolute} increase in optimal error upon adding inputs, it does not preclude $I_{TS}>0$. Whenever site history and neighbouring plants reveal overlapping information about the same underlying signal, adding either stream lowers optimal risk, whereas adding the second stream once the first is present yields little or no further gain; consequently, $I_{TS}>0$ holds even with infinite training data. We therefore distinguish two mechanisms behind a positive interaction: (i) \emph{information overlap}, which is intrinsic to the optimal predictor, and (ii) \emph{estimation effects}, whereby finite training data and a model's input-mixing inductive bias make the combined tensor harder to fit. Only estimation effects diminish as training data grow, which we test directly in Section~\ref{sec:res-lc}.

\section{Sample-conditioned input gating}
\label{sec:method}

\begin{figure}[t]
\centering
\includegraphics[width=\textwidth]{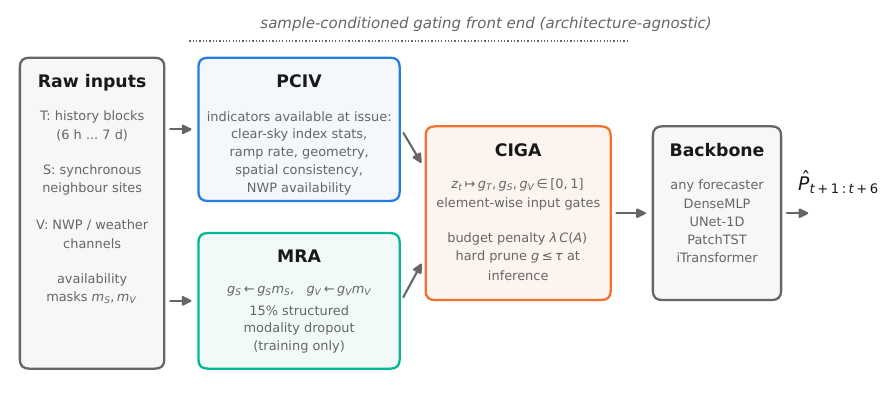}
\caption{Gating front end. A conditioning vector computed from quantities available at forecast issue time (PCIV, or raw observations in the RawDyn control) is mapped by CIGA to per-sample gates on 6-h history blocks, neighbour series and weather inputs; MRA multiplies the gates by availability masks and applies structured modality dropout during training.}
\label{fig:framework}
\end{figure}

Figure~\ref{fig:framework} illustrates the evaluated front end. Positioned upstream of an unmodified backbone, it rescales input tensors via three lightweight components.

\paragraph{Conditioning vector (PCIV)} A 19-dimensional vector assembled exclusively from quantities observable at forecast issue time: the most recent 6\,h of target power; the analytical astronomical clear-sky envelope $c_t=\max(0,\sin\alpha_t)$ over the same 6\,h, where $\alpha_t$ is solar elevation; the mean and standard deviation of the stabilised clear-sky index $k_t=P_t/(c_t+0.05)$; the mean absolute hourly ramp rate; the cross-site variance of $k$ across up to four correlated neighbours (spatial consistency); the mean deterministic clear-sky envelope over the 6-h forecast window; and binary availability flags for neighbours and weather inputs. Day-of-year encodings are omitted to preserve hemisphere invariance.

\paragraph{Gating (CIGA)} The conditioning vector passes through one hidden layer (64 units, layer normalisation, GELU) to three linear sigmoid heads producing one scalar gate per 6-h history block ($N_T=28$), per neighbour ($N_S=2$ on GEFCom2014, 24 on Ausgrid-25) and per weather channel ($N_V=12$ or 8). Each input unit is multiplied element-wise by its gate. Training minimises a daytime-weighted absolute-error loss (weight 2 when $c_t>0.05$, 0.5 otherwise) plus $\lambda C$, where $C$ is the mean gate activation. The penalty was fixed at $\lambda=0.004$ prior to evaluation; Section~\ref{sec:res-budget} reports a penalty sweep. At inference, optional hard pruning zeroes all gates satisfying $g\le\tau$ ($\tau=0.05$).

\paragraph{Missingness adapter (MRA)} Neighbour and weather gates are multiplied by binary availability masks, and during training the entire spatial or weather axis is independently dropped with probability 0.15.

\paragraph{Conditioning controls} To disentangle sample dependence from engineered physical transformations, we evaluate four matched controls using the identical gating backbone (Section~\ref{sec:res-source}): a learned sample-invariant constant vector (\emph{VSN}); \emph{RawDyn}, a standardised vector containing the last 6\,h of target power, the last 2\,h of up to four neighbours and the two availability flags, with hidden width adjusted so gate parameter count matches PCIV ($+0.19\%$ on GEFCom2014, $-0.64\%$ on Ausgrid-25); \emph{RawDyn+PCIV}, concatenating both inputs at matched gate size; and \emph{PCIV-as-input}, which fixes all gates to one and appends the encoded PCIV representation directly to the backbone input.

\section{Experimental setup}
\label{sec:setup}

\subsection{Datasets}

\paragraph{GEFCom2014-Solar}
The solar track of GEFCom2014 \citep{hong2016gefcom} provides hourly normalised power for three Australian zones and 12 ECMWF forecast variables issued once daily at 00\,UTC. We adopt the preprocessed release of Dumas et al.~\cite{dumas2022nf} in which accumulated radiation and precipitation fields are differenced into hourly values. Because that release shifts each zone series forward by ten rows to Australian Eastern Standard Time---which we verified from monthly median clear-day peak hours (11--13\,h in file time across the three zones)---we convert timestamps back to UTC throughout. Analytical solar geometry uses a southeastern Australia proxy coordinate ($35.5^\circ$S, $149.1^\circ$E) because exact zone locations are unpublished. Chronological splits cover 2 April 2012--2 April 2013 for training, the subsequent 90 days for validation, and 1 July 2013--1 July 2014 (365 days) for testing, sampled at bi-hourly origins.

Because only one ECMWF run is archived per day, a 6-h forecast window draws exclusively from the same UTC day's run only for origins between 00 and 18\,UTC. We therefore evaluate two origin sets:
\begin{itemize}
\item \textbf{Full-day origins (00--18\,UTC, 10:00--04:00 local).} All origins with at least one daytime target step (7\,035 samples, 25\,413 daytime points), corresponding to an idealised immediate availability of the 00\,UTC run.
\item \textbf{Late-day origins (06--18\,UTC, 16:00--04:00 local).} The subset usable under a 6-h dissemination delay (3\,750 samples, 8\,505 daytime points). Because these origins fall in late afternoon and overnight, daytime targets concentrate at longer horizons and lower irradiance (mean daytime power 0.21 vs.\ 0.33 on full-day origins).
\end{itemize}
On the late-day origin set, the NWP inputs are identical regardless of assumed dissemination delay. We evaluate both models trained on full-day origins and models trained solely on late-day origins; differences between the two reflect the training-origin distribution rather than forecast age, and are not interpreted as a latency effect.

\paragraph{Ausgrid-25}
From the Ausgrid Solar Home dataset \citep{ratnam2017ausgrid}, we deterministically select the first 25 customers (ordered by ID) with at least 725 of 731 complete gross-generation days, normalise by rated capacity, and split chronologically into July 2011--June 2012 (train), July--September 2012 (validation) and October 2012--June 2013 (test, 273 days). Eight hourly ERA5 variables \citep{hersbach2020era5} for Sydney ($33.87^\circ$S, $151.21^\circ$E) are supplied strictly over the 6\,h preceding the origin because reanalysis assimilates observations. The Ausgrid weather axis therefore probes lagged meteorological history rather than forward forecasts, and carries no NWP-timing restriction.

\paragraph{PVDAQ-34}
System 34 of the NREL PVDAQ archive \citep{nrel_pvdaq} (\emph{Andre Agassi Preparatory Academy}, Las Vegas, USA; $36.1952^\circ$N, $115.1582^\circ$W) serves as an unseen cross-continent target. Generation is normalised strictly by the published DC nameplate capacity (146.64\,kW), avoiding any use of target-site generation records. Models trained on Ausgrid-25 are evaluated without parameter updates and with neighbour and weather inputs masked out over the 365-day window ending 31 December 2013 (local standard time).

\subsection{Factorial design and model families}
Factor levels are $T\in\{6\,\mathrm{h},168\,\mathrm{h}\}$, $S\in\{0,2\}$ (GEFCom2014) or $\{0,24\}$ (Ausgrid-25), and $V\in\{3,12\}$ or $\{2,8\}$. The three core GEFCom2014 weather inputs are those most correlated with power on the training split (surface solar radiation downwards, top net solar radiation and 1000-hPa relative humidity); on Ausgrid-25 they are shortwave radiation and total cloud cover. Six model families span distinct input-mixing mechanisms: ridge regression, LightGBM \citep{ke2017lightgbm}, DenseMLP (dense channel mixing), UNet-1D (a one-dimensional convolutional encoder--decoder over the 6-h window with inputs stacked as channels), PatchTST-style history patching with channel-independent covariate encoders \citep{nie2023patchtst}, and iTransformer-style variate tokens \citep{liu2024itransformer}. Although motivated by Cross-Unet \citep{crossunet2026}, UNet-1D omits cross-attention and is not a reproduction of that architecture. Full hyperparameters appear in \ref{app:hparams}. Neural models are trained across three random seeds; tables report the error of the three-seed prediction ensemble alongside the across-seed standard deviation in parentheses, whereas Ridge and LightGBM are deterministic.

\subsection{Baselines}
Within each neural backbone we compare the gated model against \emph{Full-3D} (upper levels on all three axes), \emph{ValSel} (the factorial corner with lowest validation error), \emph{Top-K} (retaining the 25\% of input units most correlated with the target on training data) and \emph{VSN}. Across families we benchmark against Ridge and LightGBM at their validation-selected corners, as well as \emph{SolarPersistence}, which projects the recent 3-h clear-sky index onto the future astronomical envelope. Because a horizontal astronomical envelope ignores tilt and azimuth, SolarPersistence serves as a conservative reference on the rooftop systems of Ausgrid-25 and PVDAQ-34.

\subsection{Metrics and statistical inference}
Forecast accuracy is measured by daytime nMAE: mean absolute error, expressed as a percentage of rated capacity, over target points with $c_t>0.05$. Uncertainty is estimated via a paired day-block bootstrap \citep{kunsch1989} with 10\,000 resamples applied to ensemble predictions; every method within an evaluation block covers identical UTC dates and origins. Two-sided $p$-values are adjusted using the Holm step-down procedure \citep{holm1979} across all 24 interaction contrasts per evaluation block, and across the four backbones (or 12 backbone--setting pairs where specified) for method comparisons. With 10\,000 resamples the raw resolution floor is $2\times10^{-4}$, reported as $p<0.01$ after adjustment. Bootstrap intervals do not incorporate random-seed variance; for iTransformer, whose single-seed errors vary by up to 0.8\pp, seed-level dispersion should be read alongside the reported standard deviations.

\subsection{Protocol and reproducibility}
The experimental protocol---including the pre-specified decision rule for the gating-source comparison (Section~\ref{sec:res-source})---was frozen prior to executing the revision suite, following an earlier audit that restricted ERA5 to past steps, adopted de-accumulated GEFCom2014 radiation fields, corrected the GEFCom2014 local-time shift, removed day-of-year features and replaced empirical clear-sky envelopes with analytical ones. Test splits had been inspected during pre-audit runs, but no hyperparameter was selected on test data. Code, the frozen protocol and per-day paired errors accompany this submission (see Data availability).

\section{Results}
\label{sec:results}

\subsection{Overlap of history and neighbour information}
\label{sec:res-interaction}

\begin{figure}[t]
\centering
\includegraphics[width=\textwidth]{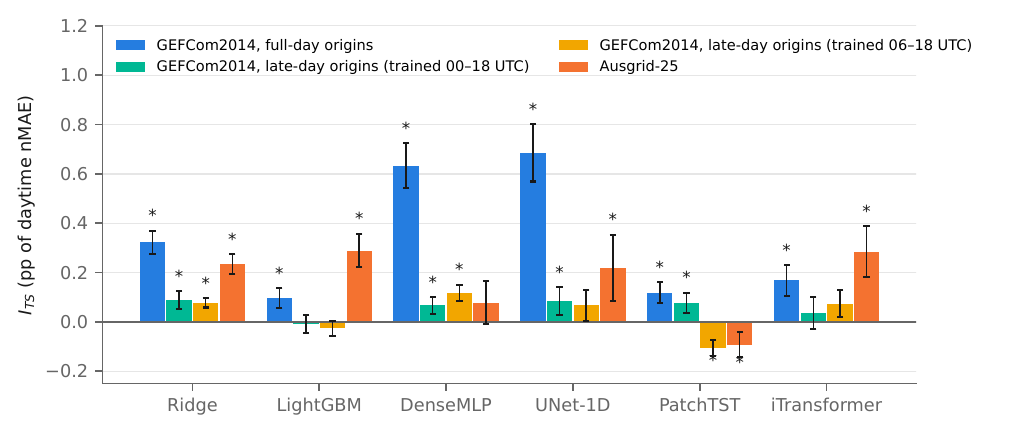}
\caption{Time--space interaction $I_{TS}$ across six model families and four evaluation sets. Error bars show per-contrast 95\% day-block bootstrap intervals; $\ast$ marks significance after 24-contrast Holm adjustment.}
\label{fig:its}
\end{figure}

Table~\ref{tab:its} and Figure~\ref{fig:its} report $I_{TS}$ across all four evaluation blocks. On GEFCom2014 with full-day origins, $I_{TS}$ is positive for all six model families---spanning 0.096\pp\ (LightGBM) to 0.687\pp\ (UNet-1D)---and every contrast remains significant after 24-test Holm correction. On Ausgrid-25, $I_{TS}$ is positive and Holm-significant for four families (Ridge, LightGBM, UNet-1D and iTransformer; 0.22--0.29\pp), not detectably different from zero for DenseMLP, and negative for PatchTST ($-0.09$\pp). On late-day GEFCom2014 origins the contrasts are smaller: four of six remain significantly positive under full-day training, and two of six under late-day training, where PatchTST is again negative.

\begin{table}[t]
\centering
\footnotesize
\setlength{\tabcolsep}{4pt}
\caption{Time--space interaction $I_{TS}$ (pp of daytime nMAE, averaged over the two weather levels) with 95\% day-block bootstrap intervals. $^{\ast}$: Holm-adjusted $p<0.05$ over the 24 contrasts of the evaluation set. Positive values indicate overlap between history and neighbours.}
\label{tab:its}
\begin{adjustbox}{max width=\textwidth}
\begin{tabular}{lcccc}
\toprule
 & GEFCom2014 & \multicolumn{2}{c}{GEFCom2014, late-day origins} & Ausgrid-25 \\
\cmidrule(lr){3-4}
Family & full-day origins & trained 00--18 UTC & trained 06--18 UTC & \\
\midrule
Ridge & $+$0.322$^{\ast}$ [0.27, 0.37] & $+$0.089$^{\ast}$ [0.05, 0.12] & $+$0.078$^{\ast}$ [0.06, 0.10] & $+$0.234$^{\ast}$ [0.20, 0.27] \\
LightGBM & $+$0.096$^{\ast}$ [0.06, 0.14] & $-$0.009 [$-$0.05, 0.03] & $-$0.027 [$-$0.06, 0.00] & $+$0.289$^{\ast}$ [0.22, 0.36] \\
DenseMLP & $+$0.632$^{\ast}$ [0.54, 0.73] & $+$0.067$^{\ast}$ [0.03, 0.10] & $+$0.117$^{\ast}$ [0.08, 0.15] & $+$0.078 [$-$0.01, 0.17] \\
UNet-1D & $+$0.687$^{\ast}$ [0.57, 0.80] & $+$0.085$^{\ast}$ [0.03, 0.14] & $+$0.067 [0.00, 0.13] & $+$0.217$^{\ast}$ [0.08, 0.35] \\
PatchTST & $+$0.118$^{\ast}$ [0.08, 0.16] & $+$0.078$^{\ast}$ [0.04, 0.12] & $-$0.105$^{\ast}$ [$-$0.14, $-$0.07] & $-$0.092$^{\ast}$ [$-$0.14, $-$0.04] \\
iTransformer & $+$0.168$^{\ast}$ [0.10, 0.23] & $+$0.036 [$-$0.03, 0.10] & $+$0.073 [0.02, 0.13] & $+$0.284$^{\ast}$ [0.18, 0.39]
\\
\bottomrule
\end{tabular}\end{adjustbox}
\end{table}

Two caveats merit emphasis. First, positive overlap describes sub-additive returns rather than absolute harm from full inputs: on full-day GEFCom2014 origins, the validation-selected corner for DenseMLP and UNet-1D remains the full input set (Table~\ref{tab:gef-full}). Second, $I_{TS}$ is the most consistent contrast across families. The remaining second-order contrasts and the third-order contrast $I_{TSV}$ reverse sign across model families (\ref{app:inter}): for instance, $I_{TV}$ is negative for neural backbones on GEFCom2014 (history and NWP forecasts complement each other) yet positive for LightGBM. We therefore make no general directional claim for those terms.

\begin{figure}[t]
\centering
\includegraphics[width=\textwidth]{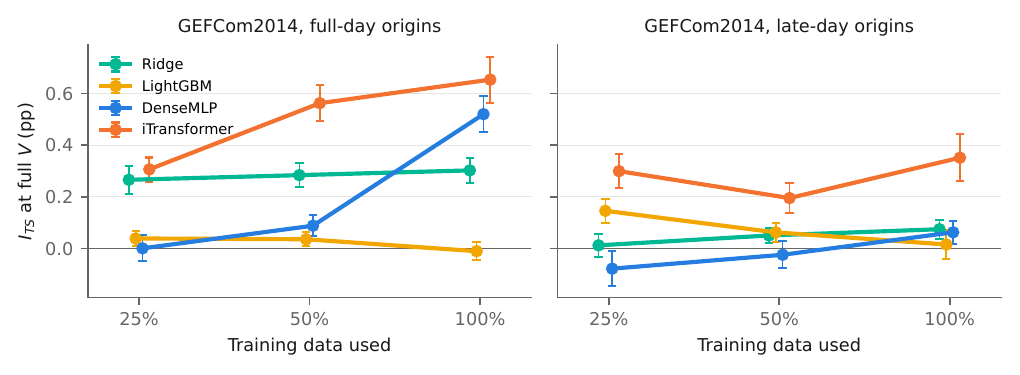}
\caption{$I_{TS}$ at the full weather level versus fraction of training days used on GEFCom2014. Markers show the mean across three stratified draws (single draw at 100\%); error bars denote 95\% day-block bootstrap intervals of the draw-averaged contrast.}
\label{fig:lc}
\end{figure}

\paragraph{Learning curve}
\label{sec:res-lc}
To distinguish the two mechanisms of Section~\ref{sec:two-sources}, we re-estimated $I_{TS}$ (at the full weather level) using 25\% and 50\% of training days drawn via month-stratified random sampling across three draws each (Figure~\ref{fig:lc}, \ref{app:lc}). On full-day origins, $I_{TS}$ does not shrink as training data grow for Ridge (0.27, 0.28, 0.30\pp\ at 25\%, 50\%, 100\%), DenseMLP (0.00, 0.09, 0.52\pp) or iTransformer (0.31, 0.56, 0.65\pp), actually strengthening in both neural models; it declines toward zero only for LightGBM (0.04, 0.04, $-0.01$\pp). For a low-variance linear model like Ridge, a persistent positive contrast across sample sizes is consistent with information overlap under the reasoning of Section~\ref{sec:two-sources}. The upward trajectory for DenseMLP and iTransformer suggests that larger training sets allow each backbone to extract stronger individual signals from history and neighbours, exposing their shared overlap. For LightGBM, the decline indicates that its modest interaction partly reflects finite-sample estimation effects. Given a single year of training records, extrapolation beyond this sample range remains open.

\paragraph{Weather regimes}
On Ausgrid-25, where regime-stratified factorial corners were exported, we partitioned forecast windows ex post by realised clear-sky index and ramp magnitude (clear: non-ramp windows with mean index $\ge0.65$; ramp: top quartile of maximum hourly change; overcast: non-ramp windows with mean index $<0.35$). Across five model families, $I_{TS}$ is strongly positive in clear windows (0.34--1.13\pp) and ramp windows (0.14--1.02\pp), but reverses to negative in overcast windows ($-0.24$ to $-1.10$\pp), with Ridge as the sole exception ($+0.41$\pp) and PatchTST non-significant under clear and ramp skies (\ref{app:regime}). History and neighbours thus overlap primarily during bright and transitional conditions, while complementing each other under persistent overcast. Because regime labels rely on realised outcomes, this stratification is descriptive.

\subsection{Gated backbones versus static input sets and LightGBM}
\label{sec:res-plugin}

Tables~\ref{tab:gef-full}--\ref{tab:aus} summarise daytime nMAE and paired bootstrap differences; nRMSE and horizon-stratified errors are archived in the accompanying per-day CSV files.

\paragraph{GEFCom2014, full-day origins}
Across all four neural backbones, sample-conditioned gating significantly outperforms ValSel by 0.22--0.57\pp, VSN by 0.10--0.33\pp\ and Top-K by 0.75--2.82\pp\ after Holm correction (Table~\ref{tab:gef-full}). Nevertheless, none of the gated neural backbones surpasses LightGBM at its validation-selected corner (6.258\%): gated DenseMLP, PatchTST and iTransformer trail LightGBM by 0.35--1.09\pp, while gated UNet-1D (6.388\%) trails by a non-significant 0.13\pp.

\begin{table}[t]
\centering
\footnotesize
\setlength{\tabcolsep}{3pt}
\caption{GEFCom2014, full-day origins (00--18\,UTC). Daytime nMAE (\%) of the three-seed ensemble (across-seed s.d.\ in parentheses). $\Delta$: paired difference in pp (positive favours the gated model) with 95\% interval; $^{\ast}$: Holm-adjusted $p<0.05$ across the four backbones. Bold: lowest error per backbone.}
\label{tab:gef-full}
\begin{adjustbox}{max width=\textwidth}
\begin{tabular}{lccccccc}
\toprule
Backbone & Full-3D & ValSel & Top-K & VSN & Gated & $\Delta$ vs ValSel & $\Delta$ vs LightGBM \\
\midrule
DenseMLP & 6.912 & 6.912 & 7.667 & 6.726 & \textbf{6.630} (0.027) & $+$0.283$^{\ast}$ [0.20, 0.37] & $-$0.372$^{\ast}$ [$-$0.50, $-$0.24] \\
UNet-1D & 6.787 & 6.787 & 7.132 & 6.611 & \textbf{6.388} (0.025) & $+$0.400$^{\ast}$ [0.31, 0.49] & $-$0.130 [$-$0.28, 0.01] \\
PatchTST & 7.168 & 7.168 & 9.422 & 6.751 & \textbf{6.603} (0.026) & $+$0.565$^{\ast}$ [0.46, 0.67] & $-$0.345$^{\ast}$ [$-$0.49, $-$0.20] \\
iTransformer & 7.879 & 7.570 & 8.214 & 7.675 & \textbf{7.347} (0.202) & $+$0.223$^{\ast}$ [0.10, 0.35] & $-$1.089$^{\ast}$ [$-$1.25, $-$0.92]
\\
\bottomrule
\end{tabular}\end{adjustbox}

\smallskip\raggedright\footnotesize Reference models: SolarPersistence 14.251; Ridge (ValSel) 7.897; \textbf{LightGBM (ValSel) 6.258}; LightGBM + PCIV features (ValSel) 6.233.
\end{table}

\paragraph{GEFCom2014, late-day origins}
Table~\ref{tab:gef-late} presents the corresponding evaluation on late-day origins. Relative to static selection, gating again beats ValSel across every backbone and both training-origin sets (0.11--0.65\pp). Against VSN, it wins across all four backbones under late-day training, whereas under full-day training it beats VSN only on PatchTST, ties on DenseMLP and UNet-1D, and trails on iTransformer ($-0.22$\pp). Static Top-K outperforms gated iTransformer under late-day training ($-0.24$\pp, Holm-adjusted $p=0.047$) and ties UNet-1D. LightGBM (4.65\%) outperforms every gated neural model by 0.26--1.89\pp.

\begin{table}[t]
\centering
\footnotesize
\setlength{\tabcolsep}{3pt}
\caption{GEFCom2014, late-day origins (06--18\,UTC). Layout as in Table~\ref{tab:gef-full}. (a) Models trained on full-day origins; (b) models trained on late-day origins. NWP inputs are identical in (a) and (b).}
\label{tab:gef-late}
\begin{adjustbox}{max width=\textwidth}
\begin{tabular}{lccccccc}
\toprule
Backbone & Full-3D & ValSel & Top-K & VSN & Gated & $\Delta$ vs ValSel & $\Delta$ vs LightGBM \\
\midrule
\multicolumn{8}{l}{\textit{(a) trained on 00--18\,UTC origins}}\\
DenseMLP & 5.543 & 5.543 & 6.089 & 5.419 & \textbf{5.402} (0.055) & $+$0.141$^{\ast}$ [0.09, 0.19] & $-$0.750$^{\ast}$ [$-$0.91, $-$0.60] \\
UNet-1D & 5.080 & 5.080 & 5.138 & 4.996 & \textbf{4.975} (0.026) & $+$0.105$^{\ast}$ [0.03, 0.18] & $-$0.322$^{\ast}$ [$-$0.48, $-$0.17] \\
PatchTST & 5.875 & 5.875 & 7.024 & 5.450 & \textbf{5.221} (0.054) & $+$0.654$^{\ast}$ [0.51, 0.80] & $-$0.568$^{\ast}$ [$-$0.74, $-$0.41] \\
iTransformer & 6.856 & 6.793 & 6.849 & \textbf{6.301} & 6.521 (0.399) & $+$0.272$^{\ast}$ [0.15, 0.39] & $-$1.869$^{\ast}$ [$-$2.08, $-$1.67]
\\
\midrule
\multicolumn{8}{l}{\textit{(b) trained on 06--18\,UTC origins}}\\
DenseMLP & 5.541 & 5.589 & 5.970 & 5.440 & \textbf{5.348} (0.045) & $+$0.241$^{\ast}$ [0.16, 0.32] & $-$0.693$^{\ast}$ [$-$0.86, $-$0.53] \\
UNet-1D & 5.093 & 5.192 & 4.927 & 5.016 & \textbf{4.916} (0.115) & $+$0.275$^{\ast}$ [0.19, 0.36] & $-$0.261$^{\ast}$ [$-$0.42, $-$0.11] \\
PatchTST & 5.836 & 5.836 & 6.497 & 5.462 & \textbf{5.201} (0.121) & $+$0.635$^{\ast}$ [0.50, 0.77] & $-$0.546$^{\ast}$ [$-$0.73, $-$0.37] \\
iTransformer & 6.960 & 6.799 & \textbf{6.298} & 7.508 & 6.542 (0.774) & $+$0.257$^{\ast}$ [0.12, 0.40] & $-$1.886$^{\ast}$ [$-$2.10, $-$1.67]
\\
\bottomrule
\end{tabular}\end{adjustbox}

\smallskip\raggedright\footnotesize Reference models (a): SolarPersistence 11.393; Ridge (ValSel) 6.719; \textbf{LightGBM (ValSel) 4.652}; LightGBM + PCIV features (ValSel) 4.620.\\ Reference models (b): SolarPersistence 11.393; Ridge (ValSel) 6.190; \textbf{LightGBM (ValSel) 4.656}; LightGBM + PCIV features (ValSel) 4.626.
\end{table}

\paragraph{Ausgrid-25}
On Ausgrid-25 (Table~\ref{tab:aus}), gating improves every backbone over Full-3D by 0.16--0.45\pp. Because validation-selected corners coincide with the test-optimal corner $(168\,\mathrm{h}, 24, 2)$ for DenseMLP, UNet-1D and PatchTST and with Full-3D for iTransformer, Table~\ref{tab:aus} reports the hindsight-best oracle corner as an optimistic static benchmark: gated UNet-1D improves on it by $+0.38$\pp\ (Holm-adjusted $p<0.01$), while the other three backbones are not detectably different. Overall, gated PatchTST (7.283\%) is the lowest-error model on Ausgrid-25, outperforming LightGBM (7.553\%) by 0.27\pp, whereas the remaining neural backbones are not detectably different from LightGBM.

\begin{table}[t]
\centering
\footnotesize
\setlength{\tabcolsep}{3pt}
\caption{Ausgrid-25 (273 test days, past-only ERA5). Layout as in Table~\ref{tab:gef-full}, with the test-optimal (oracle) corner as the static reference and $\Delta$ computed relative to Full-3D. $\Delta$ vs LightGBM uses raw $p$. Gated and VSN values come from the ablation suite (Section~\ref{sec:res-ablation}).}
\label{tab:aus}
\begin{adjustbox}{max width=\textwidth}
\begin{tabular}{lccccccc}
\toprule
Backbone & Full-3D & Oracle corner & Top-K & VSN & Gated & $\Delta$ vs Full-3D & $\Delta$ vs LightGBM \\
\midrule
DenseMLP & 7.903 & 7.672 & 9.883 & 7.670 & \textbf{7.620} (0.030) & $+$0.283$^{\ast}$ [0.19, 0.38] & $-$0.067 [$-$0.22, 0.08] \\
UNet-1D & 8.040 & 7.971 & 9.990 & 7.981 & \textbf{7.590} (0.064) & $+$0.450$^{\ast}$ [0.34, 0.56] & $-$0.037 [$-$0.20, 0.12] \\
PatchTST & 7.696 & 7.287 & 9.501 & \textbf{7.266} & 7.283 (0.019) & $+$0.413$^{\ast}$ [0.25, 0.58] & $+$0.270$^{\ast}$ [0.12, 0.42] \\
iTransformer & 7.758 & 7.705 & 9.732 & \textbf{7.597} & 7.602 (0.060) & $+$0.156$^{\ast}$ [0.01, 0.30] & $-$0.049 [$-$0.18, 0.08]
\\
\bottomrule
\end{tabular}\end{adjustbox}

\smallskip\raggedright\footnotesize Reference models: SolarPersistence 18.421; Ridge (ValSel) 9.601; \textbf{LightGBM (ValSel) 7.553}; LightGBM (oracle corner) 7.547.
\end{table}

\subsection{Physical indicators versus raw observations as gate input}
\label{sec:res-source}

\begin{figure}[t]
\centering
\includegraphics[width=\textwidth]{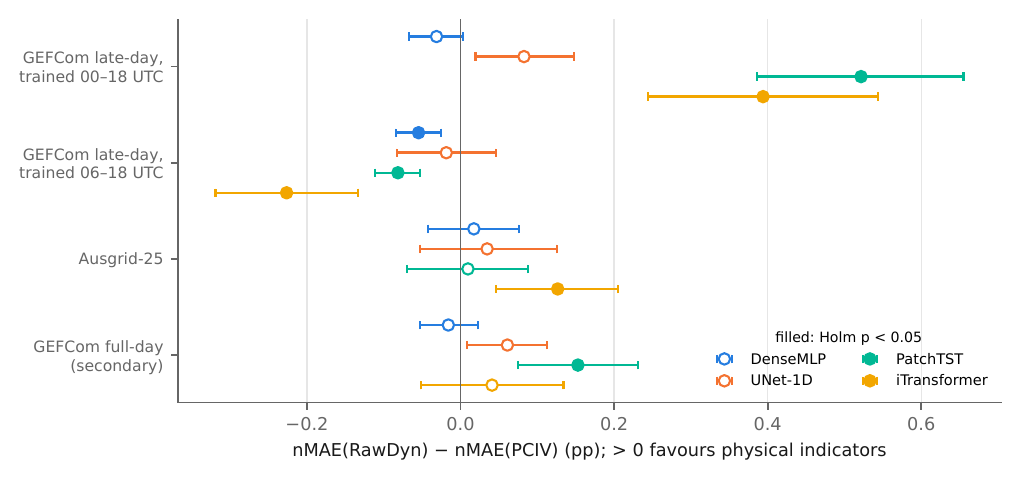}
\caption{Paired difference between RawDyn and PCIV gating with 95\% day-block bootstrap intervals. Filled markers indicate Holm-adjusted $p<0.05$.}
\label{fig:source}
\end{figure}

The VSN control differs from the full front end in two ways: its gates are constant across samples, and it omits engineered physical indicators. Table~\ref{tab:e2} and Figure~\ref{fig:source} decouple these two factors. Prior to running the experiment, we fixed a strict decision rule: retain the label \emph{physics-conditioned} only if PCIV outperformed RawDyn in at least 8 of the 12 primary comparisons (four backbones across the two late-day GEFCom2014 blocks and Ausgrid-25) after Holm adjustment, with zero significant reversals.

That criterion is not met. PCIV is significantly better in three primary comparisons (PatchTST and iTransformer on late-day origins under full-day training; iTransformer on Ausgrid-25), significantly worse in three (DenseMLP, PatchTST and iTransformer on late-day origins under late-day training), and not detectably different in six. On full-day GEFCom2014 origins (secondary), PCIV improves only PatchTST ($+0.15$\pp) and ties on the other three backbones. Concatenating both feature sets (RawDyn+PCIV) fails to beat RawDyn consistently, while feeding the encoded indicators directly to the backbone without gating (PCIV-as-input) helps UNet-1D but hurts PatchTST. Independent tree experiments reinforce this result: appending either PCIV indicators or RawDyn features to LightGBM shifts error by at most 0.03\pp, with no meaningful difference between the two feature sets (\ref{app:lgb}).

Accordingly, we classify the method as \emph{sample-conditioned gating}. Allowing gates to adapt per sample is broadly beneficial---RawDyn outperforms constant VSN in eight of 16 comparisons and trails in three---whereas the engineered physical indicators offer a compact, interpretable conditioning choice rather than an accuracy advantage over the raw observations from which they are derived.

\begin{table}[t]
\centering
\footnotesize
\setlength{\tabcolsep}{3pt}
\caption{Gating-source control: daytime nMAE (\%) of the three-seed ensemble across five parameter-matched conditioning inputs, and paired difference $\mathrm{nMAE}(\mathrm{RawDyn})-\mathrm{nMAE}(\mathrm{PCIV})$ in pp (positive favours PCIV). $^{\ast}$: Holm-adjusted $p<0.05$ over the 12 primary comparisons (first three blocks) or over the four secondary comparisons ($^\dagger$).}
\label{tab:e2}
\begin{adjustbox}{max width=\textwidth}
\begin{tabular}{llcccccc}
\toprule
Evaluation set & Backbone & VSN & RawDyn & PCIV & RawDyn+PCIV & PCIV-as-input & RawDyn$-$PCIV \\
\midrule
\multirow{4}{*}{\shortstack[l]{GEF late,\\ tr.\ 00--18}} & DenseMLP & 5.419 & \textbf{5.371} & 5.402 & 5.385 & 5.460 & $-$0.031 [$-$0.07, 0.00] \\
 & UNet-1D & 4.996 & 5.057 & 4.975 & 5.012 & \textbf{4.831} & $+$0.083 [0.02, 0.15] \\
 & PatchTST & 5.450 & 5.742 & \textbf{5.221} & 5.338 & 5.946 & $+$0.522$^{\ast}$ [0.39, 0.65] \\
 & iTransformer & \textbf{6.301} & 6.915 & 6.521 & 6.840 & 6.698 & $+$0.394$^{\ast}$ [0.24, 0.54] \\
\midrule
\multirow{4}{*}{\shortstack[l]{GEF late,\\ tr.\ 06--18}} & DenseMLP & 5.440 & \textbf{5.293} & 5.348 & 5.300 & 5.511 & $-$0.055$^{\ast}$ [$-$0.08, $-$0.03] \\
 & UNet-1D & 5.016 & 4.898 & 4.916 & 4.937 & \textbf{4.885} & $-$0.019 [$-$0.08, 0.05] \\
 & PatchTST & 5.462 & \textbf{5.120} & 5.201 & 5.211 & 5.728 & $-$0.082$^{\ast}$ [$-$0.11, $-$0.05] \\
 & iTransformer & 7.508 & 6.315 & 6.542 & \textbf{6.229} & 6.300 & $-$0.227$^{\ast}$ [$-$0.32, $-$0.13] \\
\midrule
\multirow{4}{*}{\shortstack[l]{Ausgrid}} & DenseMLP & 7.670 & 7.638 & 7.620 & \textbf{7.584} & 7.739 & $+$0.017 [$-$0.04, 0.08] \\
 & UNet-1D & 7.970 & 7.620 & \textbf{7.585} & 7.587 & 7.652 & $+$0.035 [$-$0.05, 0.13] \\
 & PatchTST & 7.266 & 7.293 & 7.283 & \textbf{7.262} & 7.619 & $+$0.010 [$-$0.07, 0.09] \\
 & iTransformer & 7.597 & 7.729 & 7.602 & 7.749 & \textbf{7.535} & $+$0.127$^{\ast}$ [0.05, 0.20] \\
\midrule
\multirow{4}{*}{\shortstack[l]{GEF full-day$^\dagger$}} & DenseMLP & 6.726 & 6.614 & 6.630 & \textbf{6.605} & 6.633 & $-$0.016 [$-$0.05, 0.02] \\
 & UNet-1D & 6.611 & 6.449 & 6.388 & 6.412 & \textbf{6.231} & $+$0.061 [0.01, 0.11] \\
 & PatchTST & 6.751 & 6.756 & 6.603 & \textbf{6.597} & 7.159 & $+$0.153$^{\ast}$ [0.07, 0.23] \\
 & iTransformer & 7.675 & 7.388 & \textbf{7.347} & 7.365 & 7.434 & $+$0.041 [$-$0.05, 0.13]
\\
\bottomrule
\end{tabular}\end{adjustbox}
\end{table}

\subsection{Module ablation}
\label{sec:res-ablation}
Table~\ref{tab:ablation} evaluates removing each module individually. Dropping CIGA (leaving modality dropout alone) significantly worsens 14 of 16 backbone--set pairs. Fixing the conditioning input to a constant (VSN) worsens 10 of 16 pairs and improves one. Removing MRA lowers in-domain error in five pairs (by up to 0.13\pp) while raising it in three, including a 0.75\pp\ jump on late-day iTransformer; MRA's principal function lies in the missing-modality transfer regime examined below.

\begin{table}[t]
\centering
\footnotesize
\setlength{\tabcolsep}{4pt}
\caption{Module ablation: daytime nMAE (\%). $^{+}$/$^{-}$: ablated model is significantly worse/better than the gated model (Holm-adjusted across all 16 pairs per column). Late-day UNet-1D values under late-day training originate from a separate run and differ from Table~\ref{tab:gef-late} by up to 0.03\pp\ owing to GPU non-determinism.}
\label{tab:ablation}
\begin{adjustbox}{max width=\textwidth}
\begin{tabular}{llccccc}
\toprule
Evaluation set & Backbone & Gated & w/o PCIV (VSN) & w/o CIGA (ModDrop) & w/o MRA & Full-3D \\
\midrule
\multirow{4}{*}{\shortstack[l]{GEF full-day}} & DenseMLP & 6.630 & 6.726$^{+}$ & 6.856$^{+}$ & 6.601 & 6.912$^{+}$ \\
 & UNet-1D & 6.388 & 6.611$^{+}$ & 6.681$^{+}$ & 6.478$^{+}$ & 6.787$^{+}$ \\
 & PatchTST & 6.603 & 6.751$^{+}$ & 7.226$^{+}$ & 6.509$^{-}$ & 7.168$^{+}$ \\
 & iTransformer & 7.347 & 7.675$^{+}$ & 7.698$^{+}$ & 7.384 & 7.879$^{+}$ \\
\midrule
\multirow{4}{*}{\shortstack[l]{GEF late,\\ tr.\ 00--18}} & DenseMLP & 5.402 & 5.419 & 5.511$^{+}$ & 5.271$^{-}$ & 5.543$^{+}$ \\
 & UNet-1D & 4.975 & 4.996 & 5.023 & 4.985 & 5.080$^{+}$ \\
 & PatchTST & 5.221 & 5.450$^{+}$ & 5.946$^{+}$ & 5.131$^{-}$ & 5.875$^{+}$ \\
 & iTransformer & 6.521 & 6.301$^{-}$ & 6.839$^{+}$ & 6.390 & 6.856$^{+}$ \\
\midrule
\multirow{4}{*}{\shortstack[l]{GEF late,\\ tr.\ 06--18}} & DenseMLP & 5.348 & 5.440$^{+}$ & 5.539$^{+}$ & 5.293$^{-}$ & 5.541$^{+}$ \\
 & UNet-1D & 4.943 & 5.025$^{+}$ & 5.064$^{+}$ & 4.927 & 5.069$^{+}$ \\
 & PatchTST & 5.201 & 5.462$^{+}$ & 5.910$^{+}$ & 5.163$^{-}$ & 5.836$^{+}$ \\
 & iTransformer & 6.542 & 7.508$^{+}$ & 6.906$^{+}$ & 7.289$^{+}$ & 6.960$^{+}$ \\
\midrule
\multirow{4}{*}{\shortstack[l]{Ausgrid}} & DenseMLP & 7.620 & 7.670 & 7.853$^{+}$ & 7.630 & 7.903$^{+}$ \\
 & UNet-1D & 7.590 & 7.981$^{+}$ & 8.056$^{+}$ & 7.734$^{+}$ & 8.040$^{+}$ \\
 & PatchTST & 7.283 & 7.266 & 7.682$^{+}$ & 7.251 & 7.696$^{+}$ \\
 & iTransformer & 7.602 & 7.597 & 7.582 & 7.552 & 7.758$^{+}$
\\
\bottomrule
\end{tabular}\end{adjustbox}
\end{table}

\subsection{Hard pruning and data volume}
\label{sec:res-budget}
\begin{figure}[t]
\centering
\includegraphics[width=\textwidth]{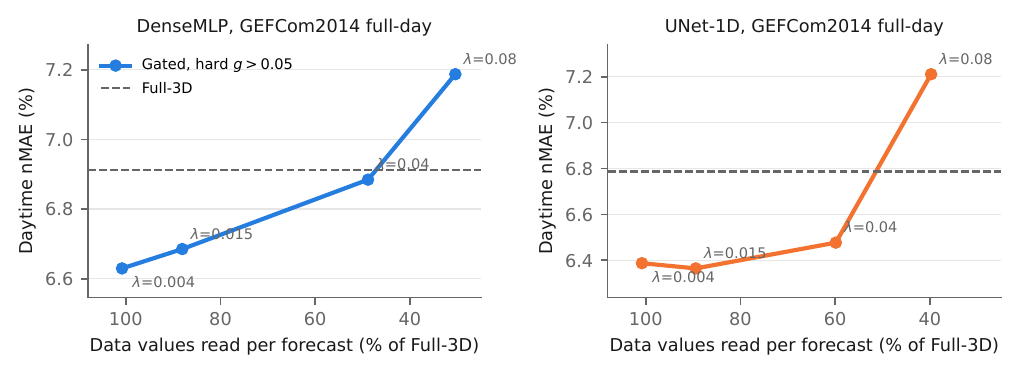}
\caption{Daytime nMAE versus scalar data values read per forecast under hard pruning on GEFCom2014 full-day origins. Dashed lines denote Full-3D.}
\label{fig:budget}
\end{figure}

At the default $\lambda=0.004$, almost no gate falls below $\tau=0.05$, so the accuracy gains above arise from continuous reweighting rather than hard pruning. Table~\ref{tab:budget} and Figure~\ref{fig:budget} sweep $\lambda$ while accounting for the actual scalar values read per forecast, taking the union of retained gated units and raw values required by PCIV. On UNet-1D at $\lambda=0.015$, reading 89.4\% of scalar values yields 6.365\%, marginally improving on the default gated model (6.388\%). At $\lambda=0.04$, UNet-1D reads 59.9\% of scalar values (54.6\% of gate units) and attains 6.477\%---still 0.310\pp\ below Full-3D (6.787\%), though 0.089\pp\ above the default gated model. DenseMLP degrades more rapidly as pruning tightens. Because evaluating the gating network adds overhead, GPU inference latency is higher than Full-3D (0.52 vs.\ 0.20\,ms per batch of 256), and a complete input tensor comprises only 252 scalars ($\approx 1$\,kB). Hard pruning is therefore valuable for interpretability and limiting operational stream dependencies, rather than for computational speed.

\begin{table}[t]
\centering
\footnotesize
\setlength{\tabcolsep}{4pt}
\caption{Hard pruning ($g>0.05$) on GEFCom2014. Units kept: share of gated units retained. Values read: union of retained data scalars and mandatory PCIV reads per forecast (percentage of Full-3D in parentheses). Latency: median across 1\,000 runs (RTX 5090 batch 256; CPU batch 1). nMAE: full-day and late-day origins (models trained on 00--18\,UTC).}
\label{tab:budget}
\begin{adjustbox}{max width=\textwidth}
\begin{tabular}{llcccccc}
\toprule
Backbone & $\lambda$ & Units kept (\%) & Values read (\%) & GPU ms & CPU ms & nMAE full & nMAE late \\
\midrule
DenseMLP & Full-3D & 100.0 & 252 (100) & 0.10 & 0.50 & 6.912 & 5.543 \\
DenseMLP & 0.004 & 100.0 & 254 (101) & 0.36 & 0.68 & 6.630 & 5.402 \\
DenseMLP & 0.015 & 86.3 & 222 (88) & 0.36 & 0.68 & 6.685 & 5.538 \\
DenseMLP & 0.040 & 44.8 & 123 (49) & 0.37 & 0.68 & 6.884 & 5.956 \\
DenseMLP & 0.080 & 25.5 & 77 (30) & 0.38 & 0.68 & 7.187 & 6.401 \\
\midrule
UNet-1D & Full-3D & 100.0 & 252 (100) & 0.20 & 0.37 & 6.787 & 5.080 \\
UNet-1D & 0.004 & 100.0 & 254 (101) & 0.53 & 0.53 & 6.388 & 4.975 \\
UNet-1D & 0.015 & 88.4 & 225 (89) & 0.51 & 0.53 & 6.365 & 4.934 \\
UNet-1D & 0.040 & 54.6 & 151 (60) & 0.52 & 0.66 & 6.477 & 5.276 \\
UNet-1D & 0.080 & 32.6 & 100 (40) & 0.52 & 0.54 & 7.211 & 5.705
\\
\bottomrule
\end{tabular}\end{adjustbox}
\end{table}

\subsection{Transfer to an unseen site}
\label{sec:res-zeroshot}
\begin{figure}[t]
\centering
\includegraphics[width=\textwidth]{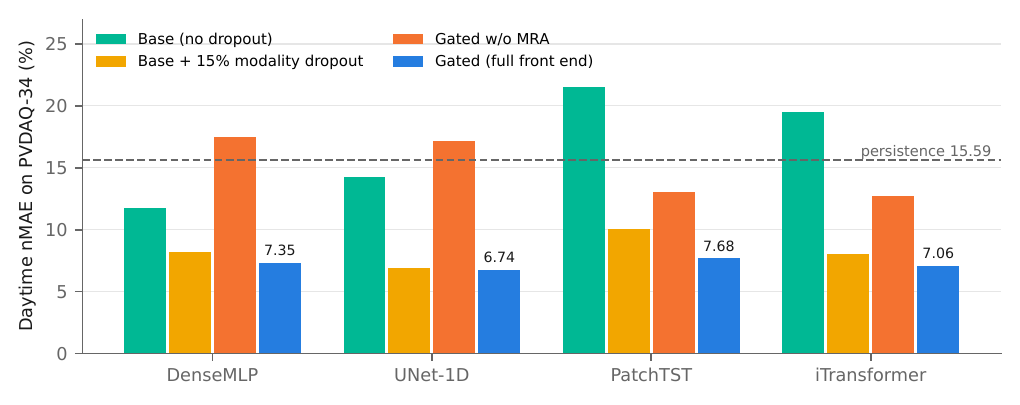}
\caption{Zero-shot daytime nMAE on PVDAQ-34 (DC nameplate normalisation) for models trained on Ausgrid-25.}
\label{fig:zs}
\end{figure}

Table~\ref{tab:zs} and Figure~\ref{fig:zs} evaluate zero-shot transfer from Ausgrid-25 to PVDAQ-34 under DC nameplate normalisation (146.64\,kW) with neighbours and weather streams absent. Without modality dropout, every unregularised backbone degrades sharply (11.7--21.5\%), as does gating without MRA (12.7--17.4\%). Benchmarked against the matched modality-dropout control (ModDrop), the full front end significantly improves DenseMLP ($+0.83$\pp), PatchTST ($+2.39$\pp) and iTransformer ($+0.97$\pp), and is not detectably different on UNet-1D. Because only one external target site is tested, this evidence remains site-specific.

\begin{table}[t]
\centering
\footnotesize
\setlength{\tabcolsep}{3pt}
\caption{Zero-shot transfer from Ausgrid-25 to PVDAQ-34 (365-day test window, absent neighbours and weather, DC nameplate normalisation): daytime nMAE (\%) and paired differences in pp (positive favours the full front end). $^{\ast}$: Holm-adjusted $p<0.05$ across the four backbones. SolarPersistence: 15.592\%.}
\label{tab:zs}
\begin{adjustbox}{max width=\textwidth}
\begin{tabular}{lcccccc}
\toprule
Backbone & Base & ModDrop & Gated w/o MRA & Gated (full) & $\Delta$ vs ModDrop & $\Delta$ vs w/o MRA \\
\midrule
DenseMLP & 11.733 & 8.178 (0.16) & 17.448 & \textbf{7.351} (0.29) & $+$0.827$^{\ast}$ [0.56, 1.10] & $+$10.097$^{\ast}$ [9.42, 10.76] \\
UNet-1D & 14.223 & 6.906 (0.23) & 17.158 & \textbf{6.739} (0.31) & $+$0.166 [$-$0.05, 0.40] & $+$10.419$^{\ast}$ [9.69, 11.12] \\
PatchTST & 21.484 & 10.068 (0.19) & 13.046 & \textbf{7.679} (0.39) & $+$2.389$^{\ast}$ [2.11, 2.66] & $+$5.367$^{\ast}$ [5.03, 5.70] \\
iTransformer & 19.516 & 8.036 (0.53) & 12.738 & \textbf{7.064} (0.52) & $+$0.972$^{\ast}$ [0.76, 1.19] & $+$5.674$^{\ast}$ [5.19, 6.17]
\\
\bottomrule
\end{tabular}\end{adjustbox}
\end{table}

\section{Mechanism analyses}
\label{sec:mechanism}

Table~\ref{tab:mech} summarises controlled structural interventions and synthetic weather-channel injections on DenseMLP, UNet-1D and iTransformer.

\paragraph{Controlled interventions}
Shuffling the distant portion of history ($t-167:t-6$) across origins elevates error by 1.8--2.2\pp, while replacing synchronous neighbours with time-misaligned random sites raises error by 0.29--0.92\pp: both axes carry detectable predictive signal on the three backbones audited here, which argues against the hypothesis that overlap stems from an uninformative input stream. Tripling duplicated core weather channels has minimal impact except on GEFCom2014 iTransformer ($+0.44$\pp), where extra copies expand the token sequence. Doubling hidden width at Full-3D reduces error on GEFCom2014 DenseMLP ($-0.14$\pp) and iTransformer ($-0.31$\pp), showing that full-input accuracy is partly capacity-constrained; whether wider models also alter $I_{TS}$ remains untested because width was doubled only at Full-3D.

\paragraph{Synthetic weather channels}
Appending 12 unit-variance synthetic weather channels spanning noiseless core copies ($\mathrm{SNR}=\infty$) to pure Gaussian noise ($\mathrm{SNR}=0$) atop the configuration with 168\,h history, no neighbours and core weather exposes two distinct mechanisms. On GEFCom2014, dense channel-mixing models (DenseMLP and UNet-1D) degrade monotonically as SNR falls---by up to 0.83 and 0.92\pp---while noiseless copies incur negligible cost (0.09 and $-0.04$\pp). By contrast, iTransformer degrades by 0.47--0.76\pp\ across every SNR level, including exact copies, indicating attention dilution with token count rather than noise contamination. On Ausgrid-25, only DenseMLP exhibits monotone noise degradation. Weakly informative channels thus penalise the dense channel-mixing architectures evaluated here, illustrating one estimation pathway through which unscreened inputs erode accuracy.

\begin{table}[t]
\centering
\footnotesize
\setlength{\tabcolsep}{4pt}
\caption{Controlled interventions and synthetic-channel injection: change in daytime nMAE (pp) relative to each reference configuration (history shuffle, weather duplication and SNR: 168\,h history, no neighbours, core weather; random neighbours: 6\,h history, all neighbours, core weather; width: Full-3D). $^{\ast}$: raw $p<0.05$.}
\label{tab:mech}
\begin{adjustbox}{max width=\textwidth}
\begin{tabular}{lcccccc}
\toprule
 & \multicolumn{3}{c}{GEFCom2014, full-day origins} & \multicolumn{3}{c}{Ausgrid-25} \\
\cmidrule(lr){2-4}\cmidrule(lr){5-7}
Condition & DenseMLP & UNet-1D & iTransformer & DenseMLP & UNet-1D & iTransformer \\
\midrule
Shuffle distant history & $+$1.942$^{\ast}$ & $+$1.817$^{\ast}$ & $+$1.801$^{\ast}$ & $+$2.151$^{\ast}$ & $+$2.212$^{\ast}$ & $+$2.123$^{\ast}$ \\
Random misaligned neighbours & $+$0.915$^{\ast}$ & $+$0.616$^{\ast}$ & $+$0.688$^{\ast}$ & $+$0.288$^{\ast}$ & $+$0.384$^{\ast}$ & $+$0.288$^{\ast}$ \\
Duplicate core weather & $+$0.073$^{\ast}$ & $+$0.029 & $+$0.442$^{\ast}$ & $+$0.074$^{\ast}$ & $+$0.098$^{\ast}$ & $+$0.056 \\
Double width (Full-3D) & $-$0.138$^{\ast}$ & $-$0.018 & $-$0.314$^{\ast}$ & $-$0.078$^{\ast}$ & $-$0.023 & $+$0.060 \\
\midrule
SNR $=\infty$ (copies) & $+$0.094$^{\ast}$ & $-$0.035 & $+$0.717$^{\ast}$ & $+$0.136$^{\ast}$ & $+$0.093 & $+$0.003 \\
SNR $=10$ & $+$0.311$^{\ast}$ & $+$0.221$^{\ast}$ & $+$0.756$^{\ast}$ & $+$0.175$^{\ast}$ & $+$0.046 & $-$0.061 \\
SNR $=1$ & $+$0.607$^{\ast}$ & $+$0.551$^{\ast}$ & $+$0.713$^{\ast}$ & $+$0.312$^{\ast}$ & $-$0.019 & $-$0.069$^{\ast}$ \\
SNR $=0.1$ & $+$0.775$^{\ast}$ & $+$0.823$^{\ast}$ & $+$0.469$^{\ast}$ & $+$0.396$^{\ast}$ & $-$0.005 & $-$0.031 \\
SNR $=0$ (pure noise) & $+$0.832$^{\ast}$ & $+$0.918$^{\ast}$ & $+$0.505$^{\ast}$ & $+$0.417$^{\ast}$ & $-$0.044 & $+$0.010
\\
\bottomrule
\end{tabular}\end{adjustbox}
\end{table}

\section{Discussion}
\label{sec:discussion}

\paragraph{Implications for forecasting system design}
Across most model families tested, extended site histories and synchronous neighbour telemetry overlap: once either stream is ingested, the marginal gain from adding the other shrinks below its standalone value. For most families, this overlap persists as training data grow, spanning the linear, tree-based and neural architectures tested here, and concentrates in clear and ramp regimes on Ausgrid-25 while reversing to complementarity under overcast skies. When deciding whether to instrument or connect neighbouring plants, operators should measure incremental gain conditional on existing history rather than in isolation; a compact factorial check on a validation split suffices.

\paragraph{The channel-independent exception}
PatchTST is the sole family exhibiting negative $I_{TS}$ on Ausgrid-25 and on late-day GEFCom2014 origins under late-day training. Encoding target patches and neighbour series in separate pathways before late fusion may allow the network to combine their signals more complementarily. Confirming this causal link would require targeted architectural ablations beyond the present scope.

\paragraph{Role and limits of sample-conditioned gating}
Within each neural backbone, sample-conditioned gating beat validation-selected static subsets across all GEFCom2014 blocks and improved on Full-3D across Ausgrid-25, matching the test-optimal static corner on three of four backbones and exceeding it on UNet-1D. Yet it did not outperform a statically configured LightGBM on GEFCom2014, nor did engineered physical indicators beat raw observations as gate inputs. For operational deployments, our primary recommendation is to tune a gradient-boosting baseline on a validation-selected input configuration; sample-conditioned gating is most useful when a neural forecaster is already required, such as in cross-site transfer where it outperformed modality dropout on three of four backbones.

\paragraph{Limitations}
Seven limitations bound these findings: (i) GEFCom2014 contains only three zones ($S\le2$), and its single daily NWP cycle restricts realistic intraday scoring to late-day origins where error magnitudes and contrasts are smaller; (ii) two-level factorial designs capture linear contrast slopes but not intermediate non-monotone optima; (iii) UNet-1D is not a reproduction of Cross-Unet; (iv) verification is deterministic rather than probabilistic; (v) zero-shot transfer is assessed on a single US installation; (vi) day-block bootstrap intervals exclude random-seed variance, which is appreciable for iTransformer; and (vii) the regime stratification relies on realised outcomes and is therefore descriptive.

\section{Conclusions}
\label{sec:conclusion}

On the two benchmarks and six model families studied here, a multi-family $2\times2\times2$ factorial study of history length, neighbour count and weather channels found that longer site histories and neighbouring measurements did not combine additively: the time--space interaction $I_{TS}$ was positive for all six model families on full-day GEFCom2014 origins and for four of six on Ausgrid-25. Learning-curve evidence shows that this overlap persists as training data expand for most families, consistent with shared physical information rather than purely finite-sample noise. Sample-conditioned input gating improved each neural backbone over its own static input configuration, but a validation-tuned LightGBM remained the strongest model on GEFCom2014 and raw observations matched engineered physical indicators as gating inputs. Candidate data streams should therefore be evaluated jointly with the telemetry already in place.

\section*{CRediT authorship contribution statement}
\textbf{Sun Ze:} Methodology, Software, Validation, Formal analysis, Investigation, Visualization, Writing -- original draft.
\textbf{Zhou Liguo:} Conceptualization, Methodology, Resources, Supervision, Project administration, Writing -- review \& editing.
\textbf{Xu Yuqing:} Data curation, Formal analysis, Validation.
\textbf{Yu Lei:} Investigation, Software, Validation.
\textbf{Jiang Mingming:} Data curation, Visualization, Writing -- review \& editing.
\textbf{Alois Knoll:} Supervision, Writing -- review \& editing.

\section*{Declaration of competing interest}
The authors declare that they have no known competing financial interests or personal relationships that could have appeared to influence the work reported in this paper.

\section*{Data and code availability}
All benchmark datasets are publicly accessible: GEFCom2014-Solar \citep{hong2016gefcom} in the de-accumulated release of Dumas et al.~\cite{dumas2022nf} (\url{https://github.com/jonathandumas/generative-models}), the Ausgrid Solar Home dataset \citep{ratnam2017ausgrid}, ECMWF ERA5 reanalysis \citep{hersbach2020era5} and NREL PVDAQ System 34 \citep{nrel_pvdaq} (\url{https://data.openei.org/submissions/4568}). The complete reproducibility package---preprocessing, training, evaluation and statistical analysis scripts, the frozen protocol, site coordinates and capacities, and per-day paired error CSVs for all experiments---accompanies this submission and will be archived in a public repository upon publication.

\section*{Acknowledgements}
The authors thank the organisers of the Global Energy Forecasting Competition 2014, Ausgrid, the Copernicus Climate Change Service (ECMWF), the National Renewable Energy Laboratory (PVDAQ) and Jonathan Dumas et al.\ for maintaining open-access benchmark archives and preprocessing scripts.

\appendix
\section{Hyperparameters}
\label{app:hparams}
Neural backbones: AdamW (learning rate $1.3\times10^{-3}$, weight decay $10^{-4}$), cosine annealing schedule, 14 epochs, batch size 384, gradient-norm clipping at 1.0, and daytime-weighted absolute-error loss (weight 2.0 for $c_t>0.05$, 0.5 otherwise). DenseMLP: two hidden layers of 160 units with layer normalisation, GELU and dropout 0.1, followed by a linear output layer. iTransformer-style: width 96, two pre-norm encoder layers, four heads. PatchTST-style: 6-h patches, width 64, two pre-norm encoder layers, four heads, and shared channel-independent covariate encoders ($6\to32\to32$). UNet-1D: 64 base channels with one stride-2 downsampling and one upsampling stage plus skip concatenation. Gate: one hidden layer of 64 units (PCIV), with hidden widths adjusted in RawDyn (72 on GEFCom2014, 66 on Ausgrid-25) and RawDyn+PCIV (54) to match gate parameter count within 1\%. LightGBM: \texttt{regression\_l1} objective, up to 220 trees with 25-round early stopping on validation, learning rate 0.06, 31 leaves, row and column subsampling 0.8, minimum 30 samples per leaf, one model per horizon. Ridge: standardised inputs with unpenalised intercept, daytime/nocturnal sample weights $1.0/0.25$, and $L_2$ regularisation strength selected on validation from $\alpha\in\{10,10^2,10^3,10^4,5\times10^4\}$.

\section{Complete interaction contrasts}
\label{app:inter}
\begin{table}[H]
\centering
\footnotesize
\setlength{\tabcolsep}{4pt}
\caption{All interaction contrasts (pp of daytime nMAE); $^{\ast}$: Holm-adjusted $p<0.05$ over the 24 contrasts of each block.}
\begin{adjustbox}{max width=\textwidth}
\begin{tabular}{lcccccc}
\toprule
Contrast & Ridge & LightGBM & DenseMLP & UNet-1D & PatchTST & iTransformer \\
\midrule
\multicolumn{7}{l}{\textit{GEFCom2014, full-day origins (00--18 UTC), models trained on 00--18 UTC}}\\
$I_{TS}$ & $+$0.322$^{\ast}$ & $+$0.096$^{\ast}$ & $+$0.632$^{\ast}$ & $+$0.687$^{\ast}$ & $+$0.118$^{\ast}$ & $+$0.168$^{\ast}$ \\
$I_{TV}$ & $-$0.035 & $+$0.225$^{\ast}$ & $-$0.443$^{\ast}$ & $-$0.485$^{\ast}$ & $+$0.008 & $-$0.533$^{\ast}$ \\
$I_{SV}$ & $-$0.001 & $+$0.132$^{\ast}$ & $+$0.128$^{\ast}$ & $-$0.208$^{\ast}$ & $-$0.014 & $-$0.093$^{\ast}$ \\
$I_{TSV}$ & $-$0.040$^{\ast}$ & $-$0.215$^{\ast}$ & $-$0.224$^{\ast}$ & $+$0.149$^{\ast}$ & $-$0.058 & $+$0.971$^{\ast}$ \\
\midrule
\multicolumn{7}{l}{\textit{GEFCom2014, late-day origins (06--18 UTC), models trained on 00--18 UTC}}\\
$I_{TS}$ & $+$0.089$^{\ast}$ & $-$0.009 & $+$0.067$^{\ast}$ & $+$0.085$^{\ast}$ & $+$0.078$^{\ast}$ & $+$0.036 \\
$I_{TV}$ & $-$0.007 & $+$0.075 & $-$0.066 & $-$0.237$^{\ast}$ & $-$0.384$^{\ast}$ & $-$0.371$^{\ast}$ \\
$I_{SV}$ & $-$0.034$^{\ast}$ & $-$0.034 & $-$0.024 & $-$0.125$^{\ast}$ & $+$0.002 & $-$0.120$^{\ast}$ \\
$I_{TSV}$ & $-$0.030 & $+$0.049 & $-$0.011 & $+$0.099 & $-$0.163$^{\ast}$ & $+$0.631$^{\ast}$ \\
\midrule
\multicolumn{7}{l}{\textit{GEFCom2014, late-day origins (06--18 UTC), models trained on 06--18 UTC}}\\
$I_{TS}$ & $+$0.078$^{\ast}$ & $-$0.027 & $+$0.117$^{\ast}$ & $+$0.067 & $-$0.105$^{\ast}$ & $+$0.073 \\
$I_{TV}$ & $+$0.036 & $+$0.073 & $-$0.184$^{\ast}$ & $-$0.588$^{\ast}$ & $-$0.589$^{\ast}$ & $-$0.126 \\
$I_{SV}$ & $+$0.001 & $-$0.041 & $-$0.042 & $-$0.036 & $+$0.091$^{\ast}$ & $-$0.100 \\
$I_{TSV}$ & $-$0.000 & $-$0.013 & $-$0.088 & $-$0.153 & $+$0.015 & $+$0.181$^{\ast}$ \\
\midrule
\multicolumn{7}{l}{\textit{Ausgrid-25, all origins}}\\
$I_{TS}$ & $+$0.234$^{\ast}$ & $+$0.289$^{\ast}$ & $+$0.078 & $+$0.217$^{\ast}$ & $-$0.092$^{\ast}$ & $+$0.284$^{\ast}$ \\
$I_{TV}$ & $+$0.200$^{\ast}$ & $+$0.035 & $+$0.009 & $-$0.204 & $+$0.112 & $+$0.004 \\
$I_{SV}$ & $+$0.036 & $+$0.052 & $-$0.049 & $-$0.039 & $+$0.040 & $+$0.014 \\
$I_{TSV}$ & $-$0.054$^{\ast}$ & $-$0.081 & $+$0.062 & $+$0.190 & $-$0.012 & $+$0.130
\\
\bottomrule
\end{tabular}\end{adjustbox}
\end{table}

\section{Learning curve}
\label{app:lc}
\begin{table}[H]
\centering
\footnotesize
\caption{$I_{TS}$ at the full weather level (pp, 95\% interval) by share of training days used on GEFCom2014.}
\begin{adjustbox}{max width=\textwidth}
\begin{tabular}{llccc}
\toprule
Origins & Family & 25\% & 50\% & 100\% \\
\midrule
full-day & Ridge & $+$0.266 [0.21, 0.32] & $+$0.284 [0.24, 0.33] & $+$0.302 [0.25, 0.35] \\
full-day & LightGBM & $+$0.038 [0.01, 0.07] & $+$0.035 [0.01, 0.06] & $-$0.011 [$-$0.05, 0.03] \\
full-day & DenseMLP & $-$0.000 [$-$0.05, 0.05] & $+$0.088 [0.05, 0.13] & $+$0.520 [0.45, 0.59] \\
full-day & iTransformer & $+$0.306 [0.26, 0.35] & $+$0.563 [0.49, 0.63] & $+$0.654 [0.56, 0.74] \\
\midrule
late-day & Ridge & $+$0.012 [$-$0.03, 0.05] & $+$0.050 [0.02, 0.08] & $+$0.074 [0.04, 0.11] \\
late-day & LightGBM & $+$0.145 [0.10, 0.19] & $+$0.062 [0.02, 0.10] & $+$0.015 [$-$0.04, 0.07] \\
late-day & DenseMLP & $-$0.079 [$-$0.15, $-$0.01] & $-$0.025 [$-$0.08, 0.03] & $+$0.062 [0.02, 0.11] \\
late-day & iTransformer & $+$0.299 [0.23, 0.37] & $+$0.195 [0.14, 0.25] & $+$0.351 [0.26, 0.44]
\\
\bottomrule
\end{tabular}\end{adjustbox}
\end{table}

\section{Regime-stratified interactions on Ausgrid-25}
\label{app:regime}
\begin{table}[H]
\centering
\footnotesize
\setlength{\tabcolsep}{3pt}
\caption{$I_{TS}$ on Ausgrid-25 by ex-post regime of the forecast window (pp); $^{\ast}$: 95\% day-block bootstrap interval excludes zero.}
\resizebox{\textwidth}{!}{%
\begin{tabular}{lcccccc}
\toprule
Regime & Ridge & LightGBM & DenseMLP & UNet-1D & PatchTST & iTransformer \\
\midrule
Clear & $+$0.34$^{\ast}$ & $+$0.63$^{\ast}$ & $+$0.36$^{\ast}$ & $+$1.13$^{\ast}$ & $-$0.07 & $+$0.60$^{\ast}$ \\
Ramp & $+$0.14$^{\ast}$ & $+$0.81$^{\ast}$ & $+$0.49$^{\ast}$ & $+$1.02$^{\ast}$ & $-$0.06 & $+$0.81$^{\ast}$ \\
Overcast & $+$0.41$^{\ast}$ & $-$0.46$^{\ast}$ & $-$0.52$^{\ast}$ & $-$1.10$^{\ast}$ & $-$0.23$^{\ast}$ & $-$0.48$^{\ast}$ \\
\bottomrule
\end{tabular}}
\end{table}

\section{LightGBM with additional conditioning features}
\label{app:lgb}
\begin{table}[H]
\centering
\footnotesize
\caption{LightGBM at its validation-selected corner with and without PCIV indicators or RawDyn features as extra inputs: daytime nMAE (\%) and differences in pp (positive favours extra features); the final column compares both feature sets at Full-3D. $^{\ast}$: raw $p<0.05$.}
\begin{adjustbox}{max width=\textwidth}
\begin{tabular}{lcccccc}
\toprule
Evaluation set & LightGBM & + PCIV & + RawDyn & $\Delta$ PCIV & $\Delta$ RawDyn & PCIV vs RawDyn (Full) \\
\midrule
GEF full-day & 6.258 & 6.233 & 6.226 & $+$0.025 & $+$0.032$^{\ast}$ & $+$0.016 \\
GEF late, tr.\ 00--18 & 4.652 & 4.620 & 4.634 & $+$0.032 & $+$0.019 & $-$0.004 \\
GEF late, tr.\ 06--18 & 4.656 & 4.626 & 4.781 & $+$0.029 & $-$0.125$^{\ast}$ & $+$0.017 \\
Ausgrid & 7.553 & 7.541 & 7.540 & $+$0.012 & $+$0.013 & $-$0.001
\\
\bottomrule
\end{tabular}\end{adjustbox}
\end{table}

\bibliographystyle{elsarticle-num}
\bibliography{refs}

\end{document}